# A Traceable, Machine-Checkable RACI Matrix For the Lifecycle of Predictive, Generative and Agentic AI Systems

**Prof. Hernan Huwyler, MBA, CPA, CAIO, CCAR-P[*]**

Academic Director, Department of Compliance, Control and Risk Management

IE University Executive Education School and IE Law School

Maria de Molina, 15, 28006 Madrid, Spain

[*] Correspondence: hhuwyler@faculty.ie.edu; Tel: +34 915 68 96 00

## Abstract

Before the next AI agent acts, name the person who can stop it. If the honest answer is a committee, a shared inbox, or a slide that says “the business”, the allocation is not finished. This paper offers practitioners a traceable, machine-checkable RACI (Responsible, Accountable, Consulted, Informed) workbook for predictive, generative, and agentic AI: a matrix they can filter, adapt, and use. It separates two layers organizations often blur. Twenty-seven responsibilities cover company-wide governance. One hundred and fifty-eight activities, across ten stages from the business case to retirement, cover the project- and process-specific work of one system, including operation, retraining, and exit. Eighteen roles keep the allocation readable. Every record names one Responsible role for the work and a different Accountable role for its quality. Being consulted is not the same as owning the outcome. One inventory carries applicability flags for all three system types. Every activity is marked Yes or Conditional for each type, so the flags guide review but do not isolate type-specific work. The inventory does not list prompt and output-safety governance, tool authorization, bounded agent actions, or agent-specific stop and rollback. Start from one workbook rather than rebuilding governance for every model. Five rules check the structure: one Accountable role, one Responsible role, and separation of assurance from delivery. The released matrix passes them and can be rechecked after local adaptation. Passing shows consistency, not authority, audit independence, or compliance. A crosswalk links each of 38 in-scope ISO/IEC 42001 Annex A controls to at least one record: a starting map. The Excel workbook and validator are openly archived. Open it against a real charter. Ask who can approve, escalate, or stop the work, and whether that person is marked Accountable. Naming an owner does not create authority. This matrix makes that gap visible before the system acts.

## Plain language summary

AI governance can look clear in a policy, yet become uncertain when a team asks: who does each task, who is accountable, and who needs to be consulted? This paper offers an editable responsibility matrix to make those assignments visible across an AI system’s life cycle. It separates 27 company-wide governance responsibilities from 158 system activities across ten stages and maps them to 18 organizational roles. One shared lifecycle can be used for predictive, generative, and agentic AI. Notes flag issues that may depend on system design, including data rights, external-model dependencies, connected tools, delegated actions, human hand-offs, and stopping or rolling back actions. These notes are prompts for review, not complete or independently tested checklists for each AI type. The matrix distinguishes the role doing the work from the role accountable for it. Its software checks five stated structural rules; the released version passes them. A companion, judgment-based map links each of 38 in-scope ISO/IEC 42001 Annex A controls to at least one matrix record. Practitioners can adapt the Excel workbook and discuss whether assignments match actual decision authority. The checks do not prove every assignment is right or that governance works in practice; they make the design easier to inspect and improve.

# 1 Introduction

## 1.1 Problem

Organizations that develop, procure, deploy, or retire AI systems must allocate responsibility and decision authority across the system life cycle. ISO/IEC 5338:2023 describes AI-system life-cycle processes; ISO/IEC 23894:2023 and the NIST AI Risk Management Framework (AI RMF 1.0) provide risk-management guidance; and Regulation (EU) 2024/1689 (the EU Artificial Intelligence Act) assigns obligations to providers, deployers, and other actors for systems within its scope (ISO/IEC 2023a, 2023b; NIST 2023; European Union 2024). These instruments establish lifecycle, risk-management, and legal expectations, but organizations still need to translate them into internal roles, decision rights, escalation paths, and evidence of completion.

Engel and Duske (2025) address this allocation problem directly. Their design-science study develops an AI-governance RACI from a literature review and interviews with nine AI-governance leaders. They report a model combining centralized C-level accountability with responsibility distributed among specialist AI roles. Glaser and Littlebury (2024) provide a sector-specific example in pharmacovigilance, assigning accountability for most governance areas to the business-process owner rather than to a technical specialist. Kemell et al. (2025), in a multiple-case study of three companies, document different approaches to assigning AI-ethics roles. These studies show that RACI-based allocation is already being developed and applied, while indicating that role arrangements vary across organizational contexts. They do not establish one universally applicable allocation for every organization and lifecycle.

The Three Lines Model further complicates allocation. The Institute of Internal Auditors distinguishes management roles that deliver products and services and manage risk, second-line roles that provide risk expertise, support, monitoring, and challenge, and internal audit’s independent assurance role (Institute of Internal Auditors 2020). AI lifecycle activities can involve all these functions. An organization therefore needs to distinguish operational delivery from specialist challenge, approval, monitoring, and independent assurance. Without explicit assignments, these responsibilities may overlap or be allocated to roles without sufficient authority or independence to perform them.

Human oversight does not resolve the issue by itself. Green (2022), analyzing policies for government algorithms, argues that a formal requirement for a human reviewer may fail to ensure meaningful oversight if it does not account for the practical and institutional conditions needed to assess, challenge, or influence algorithmic decisions. Agentic AI adds a delegation problem: when an organization authorizes an AI agent to initiate or execute actions, it needs to define the scope of delegated authority and identify the human or organizational roles responsible for approval, monitoring, escalation, and response. Gluszak and Gluszak (2026) propose calibrating agentic-AI governance to the degree of autonomy delegated to an agent. This is a proposed framework, not empirical evidence that autonomy alone determines the appropriate governance arrangement. The problem addressed in this article is how to make lifecycle responsibilities and human decision authority explicit, traceable, and structurally consistent across predictive, generative, and agentic AI systems.

## 1.2 Related RACI work

Recent AI-governance research has begun to adapt RACI and related responsibility-allocation matrices to organizational AI work. Two directly relevant studies provide organizational starting points. Engel and Duske (2025) used a design-science approach, a literature review, and interviews with nine AI-governance leaders from multinational organizations to develop a RACI matrix for core governance activities. Their findings point to centralized accountability at the C-level alongside operational responsibility distributed among specialist AI roles. Glaser and Littlebury (2024) proposed a RACI matrix for AI and machine learning in pharmacovigilance. They assign the business-process owner accountability for most areas and argue that accountability should rest with the process owner rather than a technologist. Their matrix is organized around technical, management, and operational areas rather than lifecycle stages. Together, these studies illustrate different ways of locating accountability, but do not establish that one arrangement is universally suitable or more effective than another.

Other studies apply RACI or RASCI to specific institutional, operational, or technical settings. Kwaśniewska (2025) proposes a “RACI AI” framework for public-trust institutions, informed by 23 semi-structured interviews and intended to translate ethical and legal expectations into organizational roles and tasks. The study proposes mitigations but does not report a comparative evaluation of the framework’s effects. Poudel et al. (2026) derive a five-stage workflow and RACI matrix for municipal infrastructure decisions from an analysis of 78 coded responses involving 20 infrastructure professionals and six commercial large language models across three scenarios. Their framework assigns AI data-synthesis and option-generation tasks, while reserving contextual judgment, ethical oversight, and final decision authority to human professionals. The scenario analysis informs the framework’s design; it does not establish post-deployment effects. Tahir, Ullah, and Bodden (n.d.) propose embedding RACI assignments in lifecycle-aware AI threat modeling and extending the allocation to external actors through a RACI+X approach. The available account describes a proposed framework, not an evaluated intervention. Cooper (2026) similarly proposes HAiMR, an OSF-hosted RASCI-style model intended to make material AI participation visible while retaining accountability with a human-governed person, role, function, or entity. Cooper describes HAiMR as ready for organizational pilots, but not as an adopted standard or independently peer-reviewed methodology.

Adjacent to this work, Sun (2026) proposes a decision-rights framework rather than a RACI matrix. It argues that responsibility should be aligned with effective control, competence, and access to evidence. This is relevant to RACI design because naming an accountable role may be insufficient if that role lacks the authority or information needed to intervene, challenge a decision, or remedy a failure.

Evidence that these approaches improve governance outcomes remains limited and uneven. The interview and scenario-based studies above provide empirical inputs to framework development, but do not test post-deployment effects. Anathole (2026) reports a 24-month, single-organization comparison involving 1,247 decision events and 89 meetings, with reported results including 99.1% accuracy in role allocation and 92.4% identification of potential risk windows before operational losses. These are author-reported results from one setting; the information available here does not establish independent replication, the measurement definitions, or generalizability. Overall, the literature supports treating RACI/RASCI as a practical way to make ownership, decision authority, risk ownership, monitoring, and escalation more explicit. It does not yet provide strong cross-organizational evidence that using these matrices, by itself, improves outcomes. Accordingly, this study distinguishes the traceability and structural consistency of a matrix from the substantive correctness of its assignments and from demonstrated organizational effectiveness.

## 1.3 Gap and contribution

AI-governance RACI matrices are not new. Engel and Duske (2025) used design science, a literature review, and interviews with nine AI-governance leaders to develop a RACI matrix for core governance activities. Glaser and Littlebury (2024) provide a sector-specific RACI for pharmacovigilance, assigning accountability largely to the business-process owner. This article therefore does not claim to introduce RACI to AI governance or to present the first AI-governance RACI. Its design problem is how to make lifecycle and governance assignments inspectable, traceable to selected requirements, and mechanically testable, while distinguishing structural consistency from the correctness or effectiveness of the assignments.

We position the contribution as an improvement to a known artifact class for a known problem, rather than as an invention (Gregor and Hevner 2013). The current artifact has two connected layers: a lifecycle matrix with 158 activity records across ten stages, from business-case planning to retirement, assigned to 18 core roles; and a governance layer with 27 responsibilities mapped to those roles, with the board and chief executive retained as external-context roles where relevant. The accompanying decision log records activity decomposition, role changes, and cell resolutions.

The accompanying workbook reports that the current lifecycle matrix passes its five structural rules: 158 of 158 activities pass the single-accountability, single-responsibility, independent-assurance, and first-line-delivery checks, and all 852 populated cells pass the atomic-value check. It reports the same results for the governance layer: 27 of 27 activities pass each activity-level check, and all 85 populated cells pass the atomic-value check. Applying the same rules to the 90-activity source workbook identified two single-accountability failures, 71 non-atomic populated cells, and 31 first-line-delivery accountability failures (Huwyler 2026a). This comparison supports a claim of structural repair against the artifact’s specified rules. It does not establish that the assignments are substantively correct, that the rules are universally appropriate, that independence is effective in practice, or that using the matrix improves organizational outcomes. The rules are design constraints; passing them demonstrates consistency with those constraints, not external validation.

A separate supporting crosswalk maps ISO/IEC 42001:2023 Annex A control identifiers to lifecycle and governance activities and provides a reverse view from activities to controls. It reports at least one associated activity for each of the 38 Annex A controls. In the reverse view, 128 of 147 activities classified as controls or control evidence are linked to at least one Annex A control; 19 are reported as having no Annex A counterpart (Huwyler 2026a; ISO/IEC 2023).

Finally, the revised workbook includes an activity-ID-keyed applicability classification with three filter columns: predictive, generative and agentic AI, and an explanation field for conditional or non-obvious assignments. These columns allow readers to filter the shared lifecycle activities by AI system type. A “yes” indicates that an activity is generally relevant when in scope; “conditional” indicates that its relevance depends on the system’s architecture, data, hosting, or deployment choices. The filters are non-exclusive because a system may combine predictive, generative, and agentic capabilities. This addition makes the intended applicability of the activities more inspectable, but it does not constitute separate, validated system-type overlays: it does not by itself add distinct activity inventories, type-specific RACI assignments, standards locators, or independent validation results. The classifications are design-level judgments about the activity descriptions and should not be interpreted as evidence that every activity is necessary for every implementation. The current inventory includes cross-cutting controls relevant to generative and agentic systems, but does not separately enumerate some controls that may be important for those systems, such as prompt and output-safety governance, tool authorization, bounded agent actions, and agent-specific stop and rollback procedures. We therefore describe the new fields as applicability filters over a shared lifecycle matrix, rather than as complete predictive, generative, and agentic overlays.

The contribution supported by the current materials is thus a lifecycle-and-governance RACI artifact with a documented activity-revision history, rule-based structural checks, and a scoped, bidirectional ISO/IEC 42001 Annex A crosswalk. It extends existing RACI practice through greater inspectability and structural checkability; it does not establish that the matrix is substantively correct, legally sufficient, or effective in operation.

## 1.4 Research questions

This study addresses four related research questions.

- **RQ1** asks how comprehensively the lifecycle activities can be linked to the controls in ISO/IEC 42001:2023 Annex A, and what unmatched controls or activities appear in the control-to-activity and activity-to-control views. Traceability is operationalized as link coverage: a control is covered if at least one activity ID is associated with it, while activity coverage is calculated over activities explicitly classified as control or control-evidence activities. These measures indicate the presence of documented links; they do not establish that a link is substantively correct, that the matrix conforms to ISO/IEC 42001, or that a control operates effectively.
- **RQ2** asks whether the structural properties of the lifecycle and governance matrices can be expressed as machine-checkable rules and applied consistently to the source and revised workbooks, and what violations those checks identify. The comparison is between the 90-activity source workbook and the revised 158-activity lifecycle matrix; the increase in activity records is treated as documented decomposition and revision, not as 68 newly validated requirements.
- **RQ3** asks what the ID-linked applicability fields for predictive AI, generative AI, and agentic AI reveal about activities that are shared, conditional, or not applicable to a particular system type, and where additional activities may be needed. The fields are non-exclusive because one system may combine these capabilities. This question concerns an applicability classification over a shared matrix; it does not treat the classifications as separate, validated system-type overlays.
- **RQ4** asks whether the artifact can be mapped to the roles, decision bodies, and workflows of one company, and what contextual adaptations arise from that mapping. This is a single-organization demonstration of applicability. It is not, by itself, a test of assignment correctness, usability across organizations, or operational effectiveness.

# 2 Methods

The study followed a design science research (DSR) approach, which is appropriate for developing and examining an artifact intended to address an identified organizational problem (Hevner et al. 2004; Peffers et al. 2007). The methods distinguish three kinds of evidence: the construction of the artifact, rule-based verification of its internal structure, and demonstration of how it can be mapped to one organization. Passing the structural checks is not treated as evidence that the role assignments are substantively correct or effective in practice.

Methods and results are organized to support comparison between procedure and evidence. The standards crosswalk is described in Section 2.2 and reported in Section 3.2; the structural checks are described in Section 2.5 and reported in Section 3.3; the AI-type classification procedure is described alongside its results in Sections 2.6 and 3.4; and the organizational demonstration is described in Section 2.7 and reported in Section 3.5.

## 2.1 Design approach

The study used the six-step Design Science Research Methodology (DSRM) as a process guide: identify and motivate the problem, define the objectives of a solution, design and develop the artifact, demonstrate it, evaluate it, and communicate the results (Peffers et al. 2007). Problem identification and motivation are presented in Sections 1.1–1.3; the design objectives are stated in Sections 1.3–1.4; artifact construction and checking are described in Sections 2.2–2.6; the organizational demonstration is described in Section 2.7; and the results and artifact are communicated in the remainder of the article and its supporting materials. The contribution is positioned as an improvement to a known artifact class for a known problem, rather than as the invention of an AI-governance RACI matrix (Gregor and Hevner 2013).

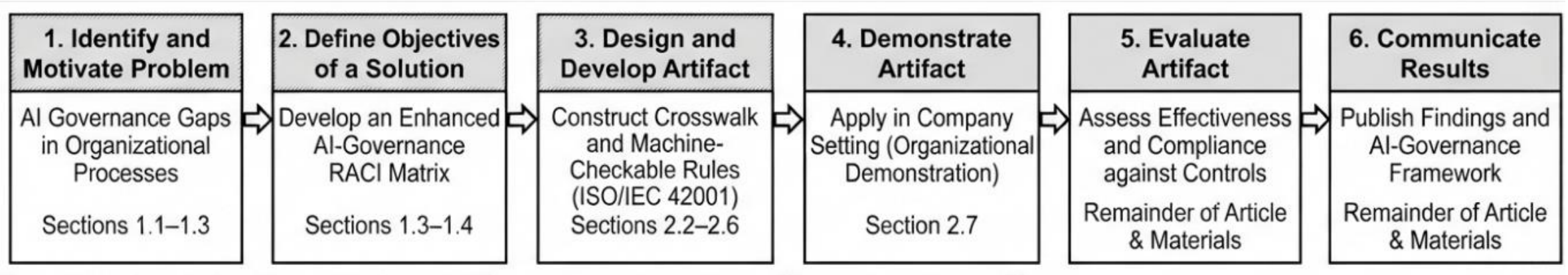

*Figure 1 Application of the DSRM Six-Step Process to the AI Governance Study*

The study also uses Hevner’s three-cycle view of DSR. The **relevance cycle** connects the artifact to an organizational setting through the company demonstration in Section 2.7. The **rigor cycle** draws on prior RACI and AI-governance research, the lifecycle and governance concepts used in the study, and the ISO/IEC 42001 Annex A control set. The **design cycle** covers the decomposition of activities, assignment of roles, construction of the crosswalk, and implementation of machine-checkable rules (Hevner 2007).

The artifact package comprises a lifecycle RACI matrix with 158 activity records across ten lifecycle stages and 18 core roles; a governance layer with 27 responsibilities; a crosswalk between ISO/IEC 42001:2023 Annex A controls and relevant activities; an activity-ID-linked file classifying applicability to predictive, generative, and agentic AI; and the associated schema, validator, and decision log. The board and chief executive are retained as external-context roles where relevant, rather than counted among the 18 core roles. The stable activity ID is used to join the lifecycle matrix, applicability file, and crosswalk without duplicating or changing the underlying activity record. The move from 90 source activities to 158 revised records is treated as decomposition and revision of the source material, not as validation of new governance requirements.

The AI-type file should contain one record per lifecycle activity ID, with separate, non-exclusive fields for **Predictive AI**, **Generative AI**, and **Agentic AI**, plus an explanation field. The fields classify an activity’s applicability; they do not create additional RACI assignments or constitute separate lifecycle matrices. To make the classification useful for filtering, the fields should use a documented controlled vocabulary such as Yes, Conditional, and No; blank values should mean missing or unclassified data, not “No.” A conditional classification should include the condition that makes the activity relevant. The file should also record who made the classifications and how they were reviewed. These are design-level judgments about activity descriptions, not automated determinations of a system’s technical type.

The standards traceability component is a separate, judgment-based crosswalk to ISO/IEC 42001:2023 Annex A, rather than a claim that every activity has a locator in every standard used by the project. The crosswalk can be represented as links between control IDs and activity IDs, allowing both a control-to-activity view and an activity-to-control view. Control coverage is measured as the proportion of Annex A controls with at least one linked activity. Reverse activity coverage is measured over the in-scope activities classified as controls or control evidence; delivery tasks excluded from matching are not counted in that denominator. Because the supplied mapping was produced by a single expert rater, these measures describe recorded link coverage, not independent confirmation that the mappings are correct (ISO/IEC 2023).

The machine-checking design separates record structure from matrix-level rules. The JSON Schema defines the structure of the machine-readable records and their permitted values; the validator applies cross-record and role-assignment checks that depend on relationships among activities, role cells, and role classifications. For the line-related checks to be reproducible, the role dictionary must identify whether each role belongs to the first, second, or third line, or is a governance role.

The validator encodes five model-specific rules.

- **R1** requires exactly one Accountable (A) role for each activity;
- **R2** requires exactly one Responsible (R) role;
- **R3** requires each populated role-assignment cell to contain one atomic RACI value rather than a combined or compound value;
- **R4** prohibits assigning A to a third-line role; and
- **R5** requires the Accountable role to belong to the first line or a governance body when the Responsible role belongs to the first line. R1, R2, R4, and R5 are assessed at the activity-row level; R3 is assessed for each populated role cell.

The same rules are applied to the source and revised workbooks. These are design constraints of this artifact: passing R4 does not establish effective audit independence, and R5 should not be read as a universal rule that makes every second-line accountability assignment inappropriate.

The evaluation approach was informed by the Framework for Evaluation in Design Science Research (FEDS), which asks researchers to specify evaluation goals, select an evaluation strategy, identify the properties to assess, and design evaluation episodes. FEDS distinguishes formative from summative evaluation and artificial from naturalistic evaluation (Venable, Pries-Heje, and Baskerville 2016). Here, the scripted checks are an **artificial evaluation** of structural conformance because they test a data artifact against predefined rules rather than observe it in operational use. The check on the release candidate is treated as summative for structural conformance. Earlier runs should be described as formative only if the development record shows that their findings informed revisions. The company mapping is reported as a demonstration; it should not be described as a naturalistic evaluation unless organizational users applied the artifact and evidence of that use was collected.

This scope is narrower than a full evaluation of organizational utility. For example, an adjacent DSR study of an AI-governance framework reports conceptual, organizational, and external-expert validation, including an organization-specific mean rating of 4.22/5.00 (Fitriyanti, Raharjo, and Fitriani 2026). That study illustrates possible evaluation methods, but its score is neither a benchmark for this matrix nor evidence about its effectiveness. Similarly, lifecycle-aware RACI work in AI threat modeling and the proposed HAiMR framework provide design prompts for linking responsibility to technical risks, external actors, AI involvement, monitoring, and human accountability; they do not independently validate the present artifact (Tahir, Ullah, and Bodden n.d.; Cooper 2026).

## 2.2 Source standards and derivation procedure

The lifecycle inventory was informed by five sources with complementary purposes: ISO/IEC 5338:2023 provided an AI-system lifecycle-process reference; ISO/IEC 23894:2023 and the NIST AI Risk Management Framework (AI RMF) 1.0 informed risk-management activities; Regulation (EU) 2024/1689 supplied the relevant legal context; and CRISP-DM provided a process reference for data-driven work (ISO/IEC 2023a, 2023b; NIST 2023; European Union 2024; Chapman et al. 2000). These sources are not interchangeable. CRISP-DM is a process reference, not an AI-governance standard; the NIST AI RMF is voluntary; and obligations under the EU AI Act depend on the system’s intended purpose, context, and the obligations applicable to the relevant actor. The five-source set is a bounded design corpus, not an exhaustive inventory of all applicable standards or legal obligations. Its use does not imply that every activity or legal obligation applies to every AI system.

The current lifecycle matrix contains 158 activity records across ten stages. Each activity has an ID used to associate it with its lifecycle stage, RACI assignments, supporting artifacts, and any linked crosswalk or applicability record. The matrix’s “artifacts/documentation” field names possible work products; it is not, by itself, a standards citation or evidence that an activity has been traced to a particular clause. The standards informed activity scope, but they did not mechanically determine the matrix’s named roles or its RACI assignments.

The released materials do not include a complete activity-to-source locator ledger for the five sources, for example, a record for every activity containing the source edition, clause or section locator, relationship type, rationale, and verification status. Accordingly, this study does not claim complete activity-level traceability to those five sources or report a coverage percentage for them. They are treated as design inputs. The quantified standards traceability reported in this article is limited to the separate ISO/IEC 42001:2023 Annex A crosswalk.

The companion AI-type file associates activity IDs with separate, non-exclusive predictive AI, generative AI, and agentic AI applicability fields, together with explanations where applicability is conditional or not self-evident. These are design-level annotations of activity applicability, not classifications prescribed by the cited standards and not separate RACI overlays. In the current proposed file, each activity is marked “Yes” or “Conditional” for all three types. The fields should therefore be described as broad applicability annotations, rather than as filters that isolate type-specific work or as evidence that the matrix contains validated predictive, generative, and agentic overlays.

The ISO/IEC 42001:2023 Annex A crosswalk is a separate, judgment-based association between control IDs and lifecycle or governance activity IDs. It provides control-to-activity and activity-to-control views. Control coverage is measured as the proportion of the 38 Annex A controls with at least one linked activity. Reverse activity coverage is measured over the 147 activity records classified as controls or control evidence; 38 delivery tasks are excluded from that denominator. Section 3.2 reports the resulting counts. A link indicates a design-level association, not equivalence between a control and an activity, conformity with ISO/IEC 42001, or evidence that a control operates effectively. The crosswalk was prepared by one expert rater; no independent second-rater review or inter-rater agreement statistic is reported. Moreover, mapping all 38 controls does not establish that all controls apply to every organization; applicability must be determined in the organization’s context.

## 2.3 Role and line model

In this study, the RACI matrix uses the Institute of Internal Auditors’ (IIA) Three Lines Model as a functional framework for allocating responsibilities, not as an organizational chart or a claim that job titles determine independence. The IIA model distinguishes the governing body’s oversight from management’s first- and second-line roles, and from the third line’s independent internal-audit assurance. First-line roles deliver products or services and manage risks in day-to-day work. Second-line roles provide specialist expertise, support, monitoring, and challenge. Both lines remain part of management and should collaborate; the third line provides independent assurance and should not own the controls it assesses (Institute of Internal Auditors 2020).

AI-governance research has applied the Three Lines Model to make risk ownership and assurance responsibilities more explicit, but the evidence should be read within each study’s scope. Schuett (2023) presents a conceptual application to AI risk governance; Tammenga (2020) discusses the model in banking, where oversight should reflect model materiality; and Schuett (2024) argues for an internal-audit function in frontier AI development. For agentic AI, Ruud, Schreyer, and Weiser (2026) emphasize collaboration across operations, risk and compliance, and internal audit. These contributions inform the role design here; they do not independently demonstrate that a Three Lines allocation, or this matrix, reduces AI risk in practice. Research on public-sector risk management likewise cautions that assigning ethical AI risks to organizational functions does not, by itself, resolve difficult questions of ownership and oversight (Sattlegger and Bharosa 2024).

The current matrix defines 18 core roles in four functional groups. Its eight first-line roles are the AI Asset Owner, Product Owner, Data Owner, Data Scientist, AI/ML Engineer, Data Engineer, AI Architect, and IT Operation Manager. Its seven second-line roles are the Chief AI Officer, AI Risk Manager, AI Compliance Manager, Data Protection Officer, Chief Information Security Officer, AI Procurement Category Manager, and AI Center of Excellence. The third line consists of the AI Internal Auditor. The two roles classified as governance bodies are the AI Committee and AI/Model Risk Committee. The matrix characterizes the AI Committee as providing strategic oversight and governing AI policies and major investments; the AI/Model Risk Committee is described as approving and monitoring AI and model risks and performance.

These committee classifications are specific to the matrix. They do not establish that either committee is the organization’s governing body in the IIA sense, or that either is independent of management. The Board of Directors and Chief Executive Officer appear as external-context roles in the governance layer, which contains 27 responsibilities; they are not part of the 18-role lifecycle vocabulary. An organization applying the matrix should map each committee and external role to its actual charter, delegated authority, reporting relationship, and decision rights. In particular, “governance body” should not be used as a proxy for “board” or “independent assurance.”

For this artifact, Responsible (R) identifies the single role assigned to perform an activity; Accountable (A) identifies the single role ultimately answerable for its completion and quality; Consulted (C) identifies roles expected to provide relevant input; and Informed (I) identifies roles to receive updates. The matrix requires exactly one R and one A for every activity, and each populated role cell contains one RACI code. Requiring exactly one R is a design choice of this matrix, not a universal rule for every RACI implementation. Because one role cell cannot contain both R and A, the two assignments occupy different role columns; this does not guarantee that different individuals fill those roles in a particular organization. Nor does a RACI assignment transfer or define statutory, contractual, or corporate legal responsibility. Organizations must map the role labels to actual offices or functions and check that each assignment has the authority, competence, and resources needed to perform it.

The role counts in the current lifecycle matrix show how this design allocates accountability. Of 158 lifecycle activities, 147 have a first-line A and 11 have a governance-body A; none has a second- or third-line A. The AI Architect holds 55 lifecycle A assignments, the AI Asset Owner 41, and the Data Owner 25. Together these three roles account for 121 of the 158 A assignments (76.6%). These counts make the allocation visible, but they do not measure workload or establish that each assignment is appropriate. They do, however, identify a useful review question: does the role assigned A have authority over the relevant business outcome as well as the technical, data, compliance, or operational work involved? In particular, the concentration of A assignments in the AI Architect and AI Asset Owner merits review against their actual mandates and capacity.

The Chief AI Officer is classified as second line in the lifecycle matrix. The role table records no lifecycle A or R assignments for the CAIO, and records 38 C and 11 I assignments. The same table records 11 combined A/R-coded appearances for the CAIO in the governance layer. The model therefore distinguishes the CAIO’s lifecycle oversight and input from its governance-level participation. This is a design choice, not a universal classification of the CAIO title: in an organization where the CAIO also owns delivery or operational outcomes, the relevant functions may need to be classified differently or separated. Several notes cells also describe a possible future move of accountability to the CAIO. These statements are commentary rather than RACI assignments and are not evaluated by the validator. If they are intended to describe a future operating state, the workbook should represent that state separately, with its effective trigger, date, decision authority, and revised role assignments.

The matrix’s structural rules help express two aspects of the line model, but their scope is limited. R4 prevents the third-line AI Internal Auditor from being A; R5 requires A to be in the first line or a governance body when a first-line role is R. These are model-specific constraints, not universal prescriptions of the IIA model. R5 does not mean that second-line accountability is inappropriate in every organizational setting. More importantly, passing R4 is not proof of effective internal-audit independence: the check does not examine reporting lines, access to the governing body, control over audit scope or resources, conflicts of interest, or management influence.

This distinction matters in the current assignment pattern. The matrix assigns the AI Internal Auditor as R for scheduled audit work and audit-findings documentation, while the AI Committee is A for those activities. That structure satisfies R4 because the A is not assigned to the third line, but it leaves a substantive independence question for organizational review. If the AI Committee is a management committee, or owns controls that the audit function examines, its accountability for audit work could compromise or appear to compromise independent assurance. The committee’s charter and relationship to the internal-audit function should therefore be checked; where appropriate, audit oversight may need to sit with the Board or a board-delegated audit committee. The role description’s reference to validating model performance should similarly be understood as independently assessing management’s validation evidence and processes, not taking over operational model validation or acceptance decisions. The Three Lines label alone cannot settle these questions (Institute of Internal Auditors 2020; Schuett 2024).

Finally, the matrix assigns RACI codes to organizational roles, not to AI systems or agents. For an agentic system, the relevant assignments should make clear who authorizes the agent’s objectives and tools, sets action limits, monitors tool calls and outcomes, handles escalation, and can pause or revoke access. The predictive, generative, and agentic fields classify activity applicability; they do not change the role assignments or create separate type-specific RACI overlays. This preserves the distinction between a system that executes work and the organizational role accountable for governing that work.

## 2.4 Unit of analysis

The unit of analysis was a matrix record. The lifecycle matrix contains 158 activity records distributed across ten lifecycle stages. A separate governance layer contains 27 responsibility records; these were analyzed separately and are not counted as lifecycle activities. Each activity record is intended to describe one discrete action–object work item and, where recorded, identifies artifacts or documentation associated with its completion.

A single responsible role is not part of the linguistic definition of an activity. Instead, the RACI rules require exactly one role assigned **R** and one role assigned **A** for each record (R1–R2). Treating an activity as one action–object unit is an editorial modeling convention: the validator checks role assignments and cell values, but cannot determine whether a natural-language description is semantically atomic or whether compound actions have been split consistently. An artifact or evidence field identifies expected or associated documentation; it does not establish that the documentation was produced, retained, or reviewed.

The matrix also includes predictive, generative, and agentic AI applicability fields with explanatory text. In the current encoding, the values are Yes and Conditional; because there is no explicit No value, these fields are best interpreted as design-level applicability annotations over a shared matrix, not as complete or independently validated, type-specific RACI overlays.

## 2.5 Structural rules R1 to R5

Let $X_L$ denote the lifecycle activity records and $X_G$ the governance responsibility records. For either layer, the matrix $M$ maps each record $x$ and assignable role $p$ to one value: blank, R, A, C, or I. The 18 assignable roles are classified as first line (8), second line (7), third line (1), or governance body (2). The Board of Directors and Chief Executive Officer are listed as external-context roles, not as assignable roles in the lifecycle matrix.

The rules were applied separately to all 158 lifecycle activities and all 27 governance responsibilities. R1, R2, R4, and R5 were checked once per record. R3 was checked against every populated assignment cell: 852 of 2,844 possible lifecycle role–activity cells and 85 of 486 possible governance-layer cells. There was no sampling; results are reported in Section 3.3.

**Table 1. Structural rules and their formal definitions**

| Rule | Name | Condition | Rationale |
| --- | --- | --- | --- |
| R1 | Single accountability | For every record $x$, $\sum_p \mathbf{1}[M(x,p) = A] = 1$. | Encodes the matrix definition of one accountable role per record. |
| R2 | Single responsibility | For every record $x$, $\sum_p \mathbf{1}[M(x,p) = R] = 1$. | Encodes the matrix definition of one responsible role per record. |
| R3 | Atomic cell values | For every record–role pair, $M(x,p) \in \{\emptyset, R, A, C, I\}$; a populated cell contains one code, not a combined or annotated code. | Supports deterministic parsing and rule checking. |
| R4 | Independent assurance | If $M(x,p) = A$, then $\mathrm{line}(p) \neq$ third. | Encodes the model’s separation of accountability from third-line assurance. |
| R5 | No second-line accountability for first-line delivery | If the role assigned R is first line, the role assigned A must be first line or a governance body. | Encodes the model’s allocation principle for first-line delivery. |

R4 is a structural safeguard informed by the Three Lines Model’s distinction between management and independent internal audit (Institute of Internal Auditors 2020; Schuett 2023). Passing R4 does **not** establish practical audit independence: the rule does not test reporting lines, authority, access, competence, or threats to objectivity. R5 is a model-specific constraint, not a universal prohibition on second-line accountability. Its condition applies when the role assigned R is first line; it does not determine whether a particular committee has the authority or independence to serve as A. The importance of assigning accountability to a business-process owner is consistent with sector-specific RACI work, but that work does not validate this exact rule (Glaser and Littlebury 2024).

### 2.6 Implementation

The supplied materials identify raci_matrix.json as the validator-facing JSON file and validate_raci.py as the Python validator. The machine-readable representation covers roles, activities, assignments, and source or provenance links where recorded. The validator applies R1–R5 and reports counts by rule and failing records or cells. These checks establish consistency with the encoded rules; they do not establish that role assignments are substantively correct, that activity descriptions are semantically atomic, or that the matrix is complete or effective in operation.

For the public release, preserve the original workbook and its full tab structure. Include a JSON export for **every worksheet**, or a manifest documenting a lossless mapping of each worksheet into the canonical JSON representation. The manifest should record the workbook’s actual worksheet names, row identifiers, column headings, and their corresponding JSON fields. The exports should retain relevant role definitions, lifecycle-stage information, the separate governance layer, AI-type applicability values and explanations, evidence/artifact fields, decision-log references, review flags, and recorded rule results. Keep the canonical raci_matrix.json as the validator input while preserving the tab-level exports for inspection and provenance.

Keep the ISO/IEC 42001 Annex A crosswalk as a separate supporting artifact rather than treating it as part of the R1–R5 validation. The crosswalk is a judgment-based, single-rater, design-level mapping; its link coverage is not evidence of assignment correctness, conformity, or operating effectiveness (Huwyler 2026a).

### 2.7 Case application procedure

The case application was a descriptive demonstration using practitioner-derived notes about the AI governance operating model of global organizations active in manufacturing, software development, and financial services. Organizational roles were mapped to the closest corresponding roles in the matrix. The operating model was then compared with the matrix to record areas of agreement, gaps, and role differences or changes. The application illustrates how the matrix can be used and adapted in one organizational context; it is not an independent validation of the matrix, a test of assignment correctness, or evidence of improved governance outcomes.

The organization, its personnel, and its systems are anonymized in the matrices based on general roles, not individuals. Sector descriptions are retained only at the broad level reported for the case. The account should be read as a single-organization demonstration, not as evidence that the model will transfer unchanged to other organizations.

### 2.8 Reproducibility

The structural checks in Section 3.3 can be reproduced from release v1.0.0 of the supporting repository. They need the exact JSON input, raci_matrix.json, and the validator version that produced the results, validate_raci.py version 1.0.0.

The release holds the original Excel workbook and a JSON export of each of its eight worksheets. A tab-to-JSON manifest (manifest.json) lists each worksheet file with its SHA-256 checksum, and a data dictionary defines the fields. The expected validation report is included. The ISO/IEC 42001 Annex A crosswalk sits in a separate JSON file. A JSON Schema (raci_matrix.schema.json, version 1.0.0) checks the shape of the input only. Rules R1 to R5 are not schema validation. They are implemented in validate_raci.py and documented in the README.

The README gives the Python version (3.13.18; the validator uses only the standard library), the command and input path (python scripts/validate_raci.py --input data/raci_matrix.json), and the expected output: no failures for R1 to R5 on 158 lifecycle activities (852 filled cells) and 27 governance responsibilities (85 filled cells). The analyzed snapshot is release v1.0.0, archived at https://doi.org/10.5281/zenodo.24779279The GitHub repository, https://github.com/hwyler/ai-governance-raci-model, is the working copy. The DOI is the stable link (Huwyler 2026a).

## 3 Results

The results distinguish the 158-activity lifecycle matrix from the separate governance layer of 27 responsibilities. Counts for these layers are reported separately. The structural-check results are reported for both layers; quantified standards traceability is limited to the separate ISO/IEC 42001 Annex A crosswalk (Huwyler 2026a).

### 3.1 Matrix description

The lifecycle matrix contained 158 activities across ten stages. Table 3 reports the distribution.

**Table 2. Lifecycle stages and number of activities**

| Lifecycle stage | Activities |
| --- | --- |
| Business case identification and planning | 11 |
| AI system design | 14 |
| Data collection and preparation | 20 |
| Data analysis and exploration | 9 |
| Model development and training | 17 |
| Model evaluation and validation | 11 |
| Model deployment | 21 |
| Model operation, monitoring and maintenance | 25 |
| Model retraining and updates | 14 |
| Model retirement | 16 |
| **Total** | **158** |

Operation, monitoring and maintenance was the largest stage, followed by deployment and data collection and preparation. Taken together, operation, retraining and retirement account for 55 of the 158 activities (34.8%). The inventory therefore gives substantial attention to post-deployment change and system exit, rather than representing AI governance only as a sequence of design and release gates. Activity counts, however, indicate the breadth of the modeled work—not its risk, effort, importance, or resource requirements.

The lifecycle matrix used 18 roles: eight first-line roles, seven second-line roles, one third-line role and two governance bodies. Table 4 reports the number of lifecycle assignments held by each role. The separate governance layer contains 27 responsibilities and uses the same core role vocabulary, with the Board of Directors and Chief Executive Officer included as external-context roles rather than among the 18 lifecycle roles.

**Table 3. Lifecycle RACI assignments by role**

| Line | Role | R | A | C | I |
| --- | --- | --- | --- | --- | --- |
| First | AI Asset Owner | 1 | 41 | 0 | 9 |
| First | Product Owner | 36 | 9 | 18 | 60 |
| First | Data Owner | 7 | 25 | 7 | 0 |
| First | Data Scientist | 54 | 0 | 24 | 2 |
| First | AI/ML Engineer | 41 | 4 | 42 | 0 |
| First | Data Engineer | 4 | 3 | 44 | 0 |
| First | AI Architect | 4 | 55 | 29 | 1 |
| First | IT Operation Manager | 9 | 10 | 14 | 0 |
| Second | Chief AI Officer | 0 | 0 | 38 | 11 |
| Second | AI Risk Manager | 0 | 0 | 43 | 4 |
| Second | AI Compliance Manager | 0 | 0 | 36 | 7 |
| Second | Data Protection Officer | 0 | 0 | 9 | 4 |
| Second | Chief Information Security Officer | 0 | 0 | 14 | 5 |
| Second | AI Procurement Category Manager | 0 | 0 | 8 | 12 |
| Second | AI Center of Excellence | 0 | 0 | 27 | 17 |
| Third | AI Internal Auditor | 2 | 0 | 1 | 22 |
| Governance body | AI Committee | 0 | 6 | 0 | 24 |
| Governance body | AI/Model Risk Committee | 0 | 5 | 0 | 4 |
| **Total** | | **158** | **158** | **354** | **182** |

*Note:* Table 3 counts apply to lifecycle assignments only. The Board of Directors and Chief Executive Officer are not included in the 18-role lifecycle denominator.

The 2,844 possible role–activity cells contain 852 populated cells (30.0%); the other 1,992 are blank. The populated cells comprise 158 A, 158 R, 354 C and 182 I assignments. This is a sparse responsibility map, not a dense allocation of every role to every task: a blank cell records no assigned participation in that activity, rather than necessarily indicating an omitted responsibility.

The allocation places most lifecycle accountability in the first line: first-line roles hold 147 of 158 A assignments (93.0%), while governance bodies hold 11 (7.0%). First-line roles also hold 156 of 158 R assignments (98.7%). Accountability is concentrated in three roles: the AI Architect holds 55 A assignments, the AI Asset Owner 41 and the Data Owner 25—121 assignments altogether (76.6%). This allocation makes the AI Architect a prominent accountability point, while execution is concentrated in roles such as the Data Scientist, AI/ML Engineer and Product Owner. That pattern is a feature of the modeled allocation, not evidence that these responsibilities are correctly or adequately placed. In particular, organizations applying the matrix should compare formal accountability with each role’s actual authority over business outcomes, risk acceptance and resources.

In the lifecycle layer, second-line roles appear only as C or I, with 175 C and 60 I assignments. This encodes a separation between operational delivery and specialist support or challenge; it does not establish that consultation is timely, influential or sufficiently resourced. The separate governance layer should be read alongside this result, because it allocates organization-level responsibilities separately from lifecycle work.

## 3.2 Traceability coverage

The matrix’s scope statement names several standards and frameworks as design references, including ISO/IEC 22989, ISO/IEC 23894, ISO/IEC 5338, NIST AI RMF, CRISP-DM, the EU AI Act and IEEE AI standards. The supplied lifecycle records do not provide a row-level source-and-locator ledger for those references. Consequently, the results do not quantify how many individual activities trace to each of them. The quantified traceability result is the separate reconciliation of ISO/IEC 42001:2023 Annex A controls to lifecycle activities and governance responsibilities (Huwyler 2026a; ISO/IEC 2023a).

**Table 5. Summary of ISO/IEC 42001 Annex A traceability**

| Measure | Result |
| --- | --- |
| Annex A controls included in the crosswalk | 38 |
| Controls linked to at least one matrix record | 38/38 (100%) |
| Controls linked to lifecycle activities | 36/38 |
| Controls linked to governance responsibilities | 29/38 |
| Controls linked to both layers | 27/38 |
| Controls linked to lifecycle only / governance only | 9 / 2 |
| Mean related records per control | 7.1 |
| Lifecycle activities classified as controls / control evidence | 85 / 35 |
| Lifecycle delivery tasks excluded from matching | 38 |
| Governance responsibilities treated as controls | 27 |
| Eligible lifecycle and governance records | 147 |
| Eligible records linked to at least one Annex A control | 128/147 (87.1%) |
| Eligible records with no Annex A counterpart | 19/147 (12.9%) |
| Mean Annex A controls per linked record | 2.12 |
| Maximum fan-out | 7 controls for GOV-12 |

*Note:* Lifecycle and governance coverage overlap: 27 controls are linked to both layers. The reverse-link figures include the 85 activities classified as controls, 35 classified as control evidence, and 27 governance responsibilities; delivery tasks are excluded.

The two coverage directions describe different properties. The 38/38 result means that each Annex A control in the crosswalk has at least one associated matrix record. It does not mean that every matrix record should map to Annex A. In the reverse direction, 128 of 147 eligible records are linked, while 19 have no Annex A counterpart. The crosswalk assigns those unlinked records to matters, such as risk assessment and treatment, management-system review and improvement, and lifecycle retirement, areas that are not exhausted by Annex A. Thus, full control-side link coverage and a smaller share of linked matrix records are compatible findings, not contradictory ones.

Reverse-link coverage is not uniform across lifecycle stages. All 17 eligible data-preparation records and all 11 evaluation-and-validation records are linked; the corresponding figures are 14 of 14 for deployment, 21 of 24 for operation, 8 of 9 for retraining and 3 of 14 for retirement. The retirement result should be read as a boundary of this particular Annex A crosswalk, not as evidence that the lifecycle matrix omits retirement: the matrix contains 16 retirement activities, while many end-of-life and disposal activities have no direct Annex A counterpart.

The crosswalk also shows that a relatively small set of activities supports several controls. Forty-two linked records are associated with three or more controls; GOV-12, the ethics-review responsibility, has the maximum fan-out of seven. OPS-10 (runbooks, registry and change documentation) links to six, while BIZ-09, DEP-20 and DES-11 each link to five. Such reuse can reflect legitimate cross-cutting governance mechanisms. It also means that a high-level activity should not be treated as evidence that each linked control is implemented: the control-specific decision, evidence and review still need to be identifiable.

The mapping is sensitive to how documentation activities are classified. The crosswalk includes 35 control-evidence activities among the eligible records. Its own sensitivity analysis reports that excluding documentation activities from matching would remove at least one link for 17 controls, although all 38 would retain at least one link; A.6.2.3 and A.7.5 would lose all primary links. The 38/38 result is therefore a minimum-link coverage measure whose interpretation depends partly on treating evidence-producing activities as eligible matches. It is not evidence of ISO conformity, implementation or operating effectiveness.

### 3.3 Structural check results

The reported structural checks show no failures in either matrix layer. In the lifecycle matrix, R1, R2, R4 and R5 each passed all 158 activity-level checks; R3 passed all 852 populated-cell checks. In the governance layer, R1, R2, R4 and R5 each passed all 27 activity-level checks, and R3 passed all 85 populated-cell checks.

These results establish that the assignments conform to the five encoded structural rules. They do not establish that an activity is complete, that its A or R role is the right one, or that the organization has given the role the authority and capacity to perform it. R4, in particular, establishes only that no third-line role is assigned A. It does not test reporting lines, access, objectivity, committee composition or other conditions of effective internal-audit independence. R5 likewise establishes conformance to the matrix’s allocation rule, not that a governance body assigned A has the delegated authority to exercise it.

One allocation warrants explicit organizational interpretation: the AI Internal Auditor is R for two audit-related lifecycle activities, scheduled auditing and documentation of findings, while the AI Committee is A for both. This arrangement passes R4 because the auditor is not A. Its implications for independent assurance depend on the committee’s charter, composition and relationship to the activities being audited. If the committee is a management body rather than an independent oversight body, its accountability for completing or assuring audit work could create ambiguity about who directs the audit and owns its conclusions.

R3 checks that populated cells contain one RACI code; it does not verify that activity descriptions each express one semantically atomic action. A separate heuristic screen flagged five descriptions for manual review: DES-12, DEV-03, DEP-13, DEP-14 and OPS-16. The screen is lexical and may produce false positives; these flags are review prompts, not R3 failures or proof that the records should be split.

### 3.4 Applicability annotations for predictive, generative and agentic systems

The matrix contains predictive, generative and agentic AI applicability fields, together with explanatory text. The fields use Yes and Conditional; there is no explicit No value. They are therefore applicability annotations over a shared set of 158 activities, not separate system-type inventories or independently validated, type-specific RACI models. The supplied results do not report aggregate counts by applicability value or type-specific changes to activity assignments.

The explanatory notes nevertheless make several system-dependent considerations visible. For generative systems, they identify issues such as data rights and licences, foundation-model dependencies, prompts, retrieval and fine-tuning. For agentic systems, they draw attention to connected tools and APIs, permitted actions, delegated tasks, human hand-off, stopping or rollback, and recording tool calls and executed actions. These annotations extend the matrix’s practical focus beyond model construction to the permissions and action pathways through which an AI system can affect organizational processes.

The annotations make the shared matrix more inspectable, but Conditional is not a fully specified decision rule, and the absence of No prevents the fields from explicitly marking activities as inapplicable. The results therefore support a claim of type-aware scoping, not a claim that the matrix contains complete or validated coverage of the distinct governance requirements of predictive, generative and agentic systems.

## 3.5 Use case

The case application compared the matrix with a practitioner-derived operating model from one organization active in manufacturing, software development and financial services. The case demonstrates the use of a common lifecycle and role vocabulary for examining a local governance arrangement. The case results supplied for this analysis do not include a reproducible role-mapping table or counts of matched and unmatched organizational roles, unmatched activities, or role changes. Accordingly, no numerical case-fit or gap rate is reported.

The case is best interpreted as a demonstration of applicability. Its analytical value lies in enabling questions about decision rights, not simply whether local job titles resemble matrix roles, but whether the person or body assigned A has authority over the outcome, whether the R role performs the work, and whether consultation and assurance are appropriately situated. A single organizational application without an independent assessment does not establish assignment correctness, improved governance outcomes or generalizability to other organizations.

# 4 Discussion

## 4.1 What the evidence supports

The evidence supports a bounded conclusion: the matrix is structurally consistent with its declared rules, not that its allocations have been validated in organizational practice. For the evaluated snapshot, the validation report records passes for R1–R5 across both layers: each of the 158 lifecycle activities and 27 governance responsibilities has exactly one accountable (A) and one responsible (R) assignment; populated cells use permitted RACI codes; and the encoded line constraints hold. These properties make the matrix’s structure machine-checkable. They do not establish that a role is substantively appropriate, has the authority or resources to act, or performs the assigned work. Nor does an A cell, by itself, specify the fuller accountability relationship in which an actor must explain and justify conduct to a forum that can question, judge, and impose consequences (Bovens 2007).

The distinction between structural validity and semantic judgment is also visible in the separate heuristic atomicity screen, which flagged five activity descriptions for human review. A matrix can therefore pass its cell-value and assignment rules while still containing descriptions whose scope merits closer examination. The validator should be understood as a check on encoded structure—not as proof of assignment correctness, semantic atomicity, compliance, independent assurance, or operating effectiveness.

The allocation pattern reveals more than the one-A, one-R structure. First-line roles hold 147 of 158 A assignments (93.0%) and 156 of 158 R assignments (98.7%); second-line roles appear only as consulted or informed; and governance bodies hold the remaining 11 A assignments. This is consistent with a design that places delivery primarily in the first line while limiting second-line roles to consultation and information in the lifecycle matrix. It does not show that challenge is effective in practice. Nor does the absence of a third-line A establish internal-audit independence.

One allocation deserves particular scrutiny: the AI Internal Auditor is R for two audit-related activities, while the AI Committee is A. This arrangement passes R4 because the third-line role is not accountable, but that rule does not establish the auditor’s functional independence. The committee’s A could represent governance oversight or administrative sponsorship; the matrix does not specify whether it also has influence over audit scope, findings, or reporting. Those questions depend on the committee’s charter and the auditor’s reporting arrangements. The IIA Three Lines Model, and its application to AI risk, provide role frameworks, not evidence that this particular arrangement is independent in operation (Institute of Internal Auditors 2020; Schuett 2023).

The most notable concentration is within the A assignments: AI Architect holds 55, AI Asset Owner 41, and Data Owner 25. Together these three roles account for 121 of 158 assignments (76.6%). These counts do not measure effort, complexity, or workload, so they do not establish that the roles are overloaded. They do, however, expose a consequential design question: does A for the AI Architect denote authority over a technical design deliverable, authority over deployment, or ownership of a business decision informed by the system? The aggregate assignments cannot answer that question. A role–activity matrix can make allocations explicit while leaving the decision rights attached to them, such as approval, risk acceptance, escalation, or stop authority, underspecified.

The Annex A crosswalk presents a separate, directional result. All 38 controls in scope have at least one mapped activity or governance responsibility. In the reverse direction, 128 of 147 eligible matrix records are linked to Annex A (87.1%), leaving 19 without an Annex A link. Retirement is particularly sparse in this crosswalk: 3 of 14 eligible records are linked. These measures have different denominators and answer different questions. Complete minimum-link coverage of Annex A controls does not mean that every matrix record has an Annex A counterpart. The unmatched records may reflect lifecycle responsibilities beyond the scope of Annex A, differences in mapping granularity, or omissions in the crosswalk; the result alone cannot distinguish among these explanations. Because the mapping is judgment-based, design-level, and produced by one expert rater, it should be treated as a reconciliation aid—not as evidence of conformity, completeness, or operating effectiveness (ISO/IEC 2023a; Huwyler 2026a). These quantified results apply to the Annex A crosswalk only; they should not be generalized to other standards or frameworks.

Finally, the predictive, generative, and agentic fields are applicability annotations over a shared matrix, not three independently validated overlays. Their Yes and Conditional values support filtering and inspection of type-relevant concerns, but the absence of an explicit No state means they do not represent non-applicability. The one-organization case, covering an organization active in manufacturing, software development, and financial services, provides a descriptive illustration of mapping the artifact to one operating context. It does not establish generalizability or show that using the matrix reduces incidents, improves audit outcomes, or speeds decisions.

## 4.2 Comparison with prior matrices

Engel and Duske (2025) provide a close prior example of an AI-governance RACI. Accordingly, this article does not claim to introduce RACI to AI governance. Its contribution lies instead in the particular combination reported here: a 158-activity inventory across ten lifecycle stages; a separate governance layer with 27 responsibilities; explicit, machine-checkable allocation rules; and a separate ISO/IEC 42001 Annex A crosswalk. The contribution is this artifact-centered combination and the ability to inspect its structural properties, not a claim that each component is unprecedented or absent from prior work.

The comparison with Glaser and Littlebury (2024) brings the role-concentration result into sharper focus. In their pharmacovigilance context, they emphasize accountability for the business process rather than treating technical ownership as sufficient. In the present matrix, the AI Architect has 55 A assignments, compared with 41 for the AI Asset Owner, 25 for the Data Owner, and 9 for the Product Owner. This contrast is a question for role and decision-rights review, not evidence of misallocation: the studies have different activity taxonomies, and their role labels cannot be assumed to be equivalent. In particular, the matrix does not establish whether its Product Owner, AI Asset Owner, or AI Architect has the authority of the business process owner discussed by Glaser and Littlebury. The useful next step is to relate the matrix’s A assignments to actual decision authority, rather than infer that authority from role titles alone.

The matrix is also complementary to work on internal algorithmic auditing. Raji et al. (2020), for example, describe an end-to-end audit framework; a RACI allocation can identify roles associated with audit activities, but it does not itself specify how audit evidence is gathered, assessed, or remediated. Similarly, the Three Lines Model can help frame role separation, but it cannot establish independence in a particular organization without examining reporting lines and practice (Institute of Internal Auditors 2020; Schuett 2023).

This artifact also continues Huwyler’s research on operationalizing AI governance through control-generated evidence (Huwyler 2026b). That connection is design provenance, not independent validation of the present matrix. The next evaluation should test whether the assigned roles match organizational charters and actual decision rights, whether independent reviewers agree on activity and crosswalk mappings, and how the artifact is used across multiple organizations. Design-science evaluation distinguishes checks on an artifact from evaluation of its use in context; the present results support the former more strongly than the latter (Venable, Pries-Heje, and Baskerville 2016). The central next question is therefore not only whether each activity has an A and an R, but whether the accountable role can exercise the relevant authority when a consequential decision must be approved, escalated, or stopped.

## 4.3 Contributions to AI-governance research and practice

This paper contributes a practical method for translating AI-governance expectations into explicit, reviewable allocations of work and accountability. It builds on organizational and sector-specific RACI research and brings together lifecycle activities, company-wide governance responsibilities, system-type applicability annotations, standards reconciliation, and machine-checkable assignment rules in one reusable artifact (Engel and Duske 2025; Glaser and Littlebury 2024). Its methodological contribution lies in this integrated design and its inspectability: practitioners can examine which role is assigned to an activity and how that assignment relates to the governance operating model, expected documentation, and declared structural constraints. In design-science terms, this is an improvement to an established artifact class that addresses a recognized organizational problem (Gregor and Hevner 2013).

A two-level model connecting company-wide governance with system-level work. The matrix separates 27 organization-wide governance responsibilities from 158 lifecycle activities. Engel and Duske (2025) already distinguish an organizational layer from an AI-system layer, but this paper adds one role vocabulary across both layers and five checks that run on both. The governance layer addresses responsibilities that apply across the organization’s AI arrangements, whereas the lifecycle layer identifies work for a particular system, project, or business process. This distinction helps practitioners separate ownership of common governance arrangements from responsibility for applying them in individual implementations. It also enables a more focused review of the relationship between enterprise oversight and local execution: establishing a company-wide expectation does not by itself perform, document, or review the corresponding work for a particular AI system. Because both layers use a common role vocabulary, practitioners can examine their connections without treating every corporate governance responsibility as a project task or every project control as the responsibility of a central committee. The separation is by level of application. It does not divide governance work from purely technical work.

A shared lifecycle approach for predictive, generative, and agentic AI. The artifact gives a common allocation structure spanning business-case planning, development, deployment, operation, change, and retirement, with non-exclusive applicability annotations for predictive, generative, and agentic systems. This is useful where an organization operates several AI types or combines them within one business process: practitioners can begin with a shared vocabulary while examining how architecture, data dependencies, and delegated actions affect the work required. The explanatory annotations point to foundation-model dependencies, prompts and retrieval, connected tools, permitted actions, human hand-offs, and stopping or rollback. The contribution is a system-type-aware starting point for governance design, which avoids three disconnected allocation exercises. The annotations remain design-level scoping aids. They are not complete or independently validated type-specific control inventories.

Granular activities with explicit separation of execution and accountability. The 158 activity records across ten lifecycle stages provide a more actionable unit for practitioner discussion than broad statements such as “manage AI risk” or “ensure human oversight.” For each record, the matrix distinguishes the role responsible for performing the work from the role accountable for its completion and quality. Exactly one R and one A are recorded in different role columns. This avoids compound A/R assignments. Supporting documentation examples give practitioners a basis for discussing what work products should accompany an activity. This granularity can support role-design workshops, project reviews, handovers, and examination of gaps or overlapping expectations. It also makes a substantive question easier to ask: does the accountable role possess the authority, information, competence, and resources needed to answer for the assigned outcome? Such examination connects role allocation with the broader accountability relationship and does not treat an A cell as sufficient by itself (Bovens 2007).

A responsibility map that can be checked after adaptation. The method combines a human-readable matrix with a repeatable structural-checking procedure. Organizations can adapt role names and assignments to their operating models and then assess the revised matrix against the same declared rules. The checks make missing or multiple A and R assignments, compound cell values, and violations of the encoded line constraints detectable without relying solely on visual inspection. The separate Annex A crosswalk adds another review perspective by connecting selected control expectations with lifecycle and governance records in both directions. Together, these mechanisms support disciplined adaptation: structural consistency can be checked mechanically, while the substantive appropriateness of assignments and control links remains available for professional judgment. This complements the organizational review required to establish authority and preserve independent assurance, and does not replace it (Institute of Internal Auditors 2020).

An accessible foundation for community use and further research. The Excel workbook is an entry point for practitioners who wish to inspect and adapt the matrix without working directly with code. The accompanying machine-readable files, validator, and versioned archive support more systematic examination and reproduction of the reported structural checks. For the research community, the artifact gives a concrete basis for comparing alternative allocations, reviewing crosswalk judgments, and evaluating adaptations across organizational settings. For practitioners, its immediate value is a structured set of activities and questions with which to examine an existing operating model or develop a new one. The present contribution establishes an explicit, inspectable, and structurally consistent allocation framework; independent review and organizational evaluation can build on that foundation. It is a constructive step toward making AI governance more operational. It connects organization-wide expectations with identifiable work, accountable roles, and reviewable documentation throughout the AI-system lifecycle.

## 4.4 Practical implications

A company can use the matrix as a starting point and adapt it, for example by merging roles that do not exist in a smaller organization. Because the rules are formal, the adapted version can be run through the same validator, so that local changes do not silently break single accountability or the separation of the lines. The artifacts listed for each activity can serve as the evidence an assurance review asks for. Control owners, AI asset or product owners and security experts can use the matrix to see which activities they must deliver and which they only challenge. The matrix names roles, and it does not remove the need to document who is legally responsible. Legal accountability is set by law and contract, and a RACI assignment is not a substitute for it.

## 4.5 Threats to validity

*The evidence is strongest for whether the matrix conforms to its declared structure. Several other risks are now made explicit: the Annex A crosswalk has a defined scope, activity-granularity flags identify records for human review, and the predictive, generative, and agentic fields are treated as applicability annotations rather than validated overlays. The article also makes no causal or effectiveness claim. In design-science terms, checking an artifact against its specification is distinct from validating its substantive fit and utility in organizational use (Hevner et al. 2004; Venable, Pries-Heje, and Baskerville 2016).*

***Internal validity and design bias.*** *This study does not estimate the causal effect of using the matrix, so conventional causal internal validity is not its principal concern. The relevant risk is that the author’s assumptions shaped both the assignments and the rules used to check them. The reported validation results mitigate part of that risk: they record no R1–R5 failures across the 158 lifecycle activities and 27 governance responsibilities. The checks make the specified properties, such as one A and one R per record, permitted cell values, and the encoded line constraints, consistent and inspectable. They do not independently establish that the selected role is substantively appropriate.*

*The distinction matters for R4 and R5. R4 prevents a third-line role from holding A; it does not prove that internal audit is functionally independent. R5 constrains who may be A when a first-line role is R; it does*

*not establish the effectiveness of second-line challenge. For example, the matrix’s assignment of R to the AI Internal Auditor and A to the AI Committee for audit-related work passes the encoded rule, but whether that arrangement preserves independence depends on the committee’s charter and the auditor’s reporting lines (Institute of Internal Auditors 2020).*

*The workbook’s validation output, decision log, and review flags make design choices and potential issues easier to examine. Its separate heuristic atomicity screen flags five activity descriptions for review. This helps turn an otherwise difficult-to-see granularity concern into a focused review task; it is not a semantic test, and the flags do not establish that those activities are incorrectly specified. The principal remaining concern is independent judgment: the documented development is author-led, the Annex A crosswalk is based on one expert rater, and independent agreement on assignments or mappings has not been measured.*

***Construct validity.*** *The matrix represents responsibility through a deliberately narrow RACI convention: one accountable role and one responsible role per activity or governance responsibility. This makes allocations legible and machine-checkable, but it does not capture every dimension of accountability. In particular, an A cell does not identify the forum to which the role answers, the authority available to it, or the consequences of its decisions. Accountability understood as a relationship between an actor and a forum is broader than a role assignment alone (Bovens 2007). Organizations with genuinely shared decision authority may need to separate an activity into distinct decisions or supplement the matrix with charters and escalation rules rather than interpret one A as a complete description of accountability.*

*Standards and regulations generally define requirements or processes, not an organization’s job titles. The Annex A crosswalk therefore relates controls to lifecycle activities and governance responsibilities; it should not be read as proving that the standard prescribes a particular role assignment. The crosswalk reports at least one link for each of 38 controls in scope, while 128 of 147 eligible matrix records have an Annex A link. These are different, directional measures: full minimum-link coverage of the controls does not mean every matrix record has an Annex A counterpart. The 19 unmatched records may reflect responsibilities outside the scope of Annex A, differences in mapping granularity, or omissions; the current evidence does not distinguish among these explanations. The one-rater method and locator-verification status further bound the claim. Accordingly, the result supports design-level mapping coverage, not conformity, completeness, or operating effectiveness (ISO/IEC 2023a; Huwyler 2026a).*

*The AI-type fields are similarly bounded in what they measure. Their Yes and Conditional values help users inspect applicability over a shared matrix, but the absence of an explicit No state means they do not establish exhaustive coverage or constitute independently validated predictive, generative, and agentic overlays. Making this distinction explicit limits the claim to what the fields support.*

***External validity.*** *The case demonstration concerns one organization active in manufacturing, software development, and financial services. It shows how the matrix can be considered in one operating context; it does not amount to three independent sector replications or support statistical generalization across sectors, organization sizes, or jurisdictions. Single-case evidence is better used to support contextual understanding and guide replication than to infer population-wide applicability (Yin 2018). The matrix’s explicit stages, roles, and allocation rules make adaptations inspectable, but transferability remains to be tested in other organizations.*

*The matrix and crosswalk should also be understood in relation to their documented source editions. The results do not establish that the references remain current as standards, regulations, and agentic practices evolve. A publication-date check and subsequent maintenance of the crosswalk will be needed. Overall, validity is best supported for **conformance to the declared structural rules**; it is more provisional for the **semantic appropriateness of assignments** and has not yet been established for **effectiveness or transfer across organizations***

## 4.6 Future work

Future evaluation should be built from the artifact’s current structural checks toward independent content review and use in organizational settings. The first step is a structured review by independent experts in AI governance, engineering, risk, compliance, internal audit, law, and the business processes affected by AI. Reviewers could assess activity granularity, stage placement, A and R assignments, AI-type applicability, and the Annex A mappings. Reporting agreement before adjudication, and retaining the reasons for disagreement, would show which parts of the matrix are stable across reviewers and which depend on organizational context. A Delphi process could be used where iterative expert judgment is appropriate, but consensus should not be treated as proof that an assignment is correct.

A second step is replicated evaluation in organizations that differ in size, sector, jurisdiction, and degree of reliance on externally supplied or embedded AI. Such studies could report which roles map directly to existing organizational positions, which activities require adaptation, where decision rights remain unclear, and how often reviewers disagree about assignments. Evaluation should also examine practical utility: for example, whether the matrix helps participants identify an accountable decision owner, clarify escalation or stop authority, or locate relevant evidence. These are testable proximal outcomes; claims about reduced incidents or improved compliance would require a suitable comparative design and sufficient follow-up.

The Annex A crosswalk should be reviewed independently, with locators checked against the authoritative editions and disagreements recorded. Further crosswalks to ISO/IEC 5338, ISO/IEC 23894, the NIST AI Risk Management Framework, and the EU AI Act would be valuable if they are built from an explicit activity-to-source ledger. Those frameworks are named as design references in the article, but the present quantified mapping results apply only to ISO/IEC 42001 Annex A.

Finally, agentic AI warrants a focused extension. The current annotations identify concerns such as tool and API permissions, delegated tasks, human hand-offs, safe stopping or rollback, and action logging. They do not make an AI agent a RACI role. Future research should test how to represent the distinction between a system that executes work and the person or organizational body accountable for authorizing, supervising, escalating, or stopping that work. Rather than assume that an agent can hold organizational accountability, studies could compare alternative representations and test whether they make decision authority and control boundaries clearer in practice (Bovens 2007). Together, these steps would extend the present work from structural verification to independent assessment of content, contextual transfer, and organizational utility.

# 5 Conclusions

This article presents a method and an instantiated, lifecycle-oriented RACI matrix for AI governance. It does not claim to introduce RACI to this field: prior work has already applied RACI-style allocations to AI governance and pharmacovigilance (Engel and Duske 2025; Glaser and Littlebury 2024). Its contribution is a particular combination: 158 activities across ten lifecycle stages; a separate layer of 27 governance responsibilities; explicit role, stage, and cell definitions; scripted checks against five declared structural rules; and a separate, judgment-based crosswalk to ISO/IEC 42001 Annex A. The predictive, generative, and agentic fields are applicability annotations over a shared matrix. They are not three independently validated overlays. This work also continues Huwyler's research on operationalizing AI governance through controls and evidence. That is design continuity (Huwyler 2026b).

The reported validation results show no failures of the encoded rules in either matrix layer. The validator reports no failures of R1 to R5 in either layer. We wrote both the rules and the data, so the result shows that the release matches its own specification. A second rater who assigns A and R independently for a sample of activities, with agreement reported as Cohen's kappa, would test the assignments. It does not establish that the selected roles are substantively correct, that assigned roles have the authority or resources to act, or that governance is effective in practice. Likewise, the one-organization demonstration shows that the matrix can be mapped to a complex operating context. It does not establish generalizability or demonstrate improved compliance, audit outcomes, or safety.

The allocation pattern makes a useful next question visible. Three roles (AI Architect, AI Asset Owner, and Data Owner) hold 121 of the 158 lifecycle A assignments (76.6%), and first-line roles hold 147 (93.0%). These figures do not demonstrate error or excessive workload. They identify where independent review can test whether the authority implied by an A assignment matches the decisions and outcomes for which the role is expected to answer. This matters most where technical ownership and business-process decision authority sit in different parts of an organization. An RACI cell records an allocation. By itself, it does not establish the broader relationship of answerability between an actor and a forum, and it does not give the role power to approve, challenge, escalate, or stop an action (Bovens 2007; NIST 2023). The audit assignments illustrate the same boundary: the AI Internal Auditor is R for two audit-related activities, while the AI Committee is A. This satisfies the matrix's encoded rule, but it does not establish audit independence, which depends on the committee's charter and the auditor's reporting arrangements (Institute of Internal Auditors 2020).

The crosswalk also yields an informative, directional result. Each of the 38 Annex A controls in scope has at least one mapped matrix record, while 128 of 147 eligible matrix records (87.1%) have an Annex A link. These figures answer different questions: coverage of the controls by the matrix is not the same as coverage of matrix records by Annex A. Retirement is particularly sparse in this mapping, with 3 of 14 eligible records linked. This asymmetry can help reviewers locate areas for reconciliation. It does not show whether an unmatched record is outside Annex A's scope, reflects a difference in mapping granularity, or is a mapping omission. Because the crosswalk is design-level and based on one expert rater, it is a reconciliation aid. It is not evidence of conformity, completeness, or operating effectiveness (ISO/IEC 2023a; Huwyler 2026a).

The agentic-AI annotations make a further design question salient: who in the organization authorizes delegated action, sets its boundaries, monitors it, and can require escalation or stop it? The current matrix makes activities and role assignments inspectable, but its applicability fields do not constitute validated type-specific governance overlays, and on their own they do not define those decision rights. Future evaluation should therefore test assignments with independent reviewers, examine how they correspond to actual organizational authority, and replicate the mapping in organizations with different operating models. For agentic uses in particular, this work should examine whether activity assignments are complemented by clear decision, escalation, and intervention rights before consequential actions are delegated.

The matrix does not solve the accountability problem by naming an owner. Its contribution is to make governance assumptions more explicit, reviewable, and testable, and to provide a structured basis for adapting and challenging them. Accountability becomes operational only when assigned responsibility is matched by the authority, evidence, and capacity to act.

## Declarations

### Data availability

The supporting data are archived in Zenodo release v1.0.0 (Huwyler 2026a; https://doi.org/10.5281/zenodo.24779279). The version-controlled source repository is available at https://github.com/hwyler/ai-governance-raci-model. The release contains the original Excel workbook, JSON exports of its eight worksheets, the canonical input file (data/raci_matrix.json), the manifest and data dictionary, the JSON Schema, the expected validation report, and the separate ISO/IEC 42001 Annex A crosswalk JSON. The reader-accessible Excel workbook is also available from a separate Zenodo record at https://zenodo.org/records/24779774. No case notes or identifying case material are included in the public repository or Zenodo records.

### Software availability

The validator (scripts/validate_raci.py, version 1.0.0) is available in the source repository and archived with the supporting data and validation code in Zenodo (Huwyler 2026a; https://doi.org/10.5281/zenodo.24779279). It uses only the Python standard library; the documented runtime is Python 3.13.18. The repository is under open-source license.

### AI declaration

During preparation of this manuscript, GPT6 Luna Max was used to assist with drafting and editing manuscript text from author-supplied materials and with organizing and presenting the matrix results. The author reviewed the AI-assisted material and made the final scientific and editorial decisions. Before submission, the author verified the reported values against the archived files, checked references against their original sources, and reviewed the substantive claims. The author takes responsibility for the content of the article. The AI tools are not authors.

### Competing interests

Hernan Huwyler designed the artifact described in this article. He is Academic Director of the GRC, AI and Finance executive programs at IE University, is professionally active in AI governance, has published related books, and provides related training. These roles are disclosed for transparency. The author declares that they have not affected the design, analysis, interpretation, or reporting of this research. The article does not prescribe, promote, or offer professional services. It provides an openly available tool and practical insights that AI governance practitioners can inspect, adapt, and apply in their own organizations. No external commercial entity had a role in the study design, analysis, interpretation, or decision to publish.

### Funding

No specific funding was received for this work.

### Author contributions

Hernan Huwyler: conceptualization; methodology; software; validation; formal analysis; investigation; data curation; and writing the original draft, review and editing. Retain only roles actually performed. In particular, the CRediT role validation describes the author’s contribution.

### Ethics and consent

The case demonstration presents only generic business-case reviews; no personal names or individual roles are reported.